\documentclass{article}

\usepackage{microtype}
\usepackage{graphicx}
\usepackage{booktabs}
\usepackage{xcolor}
\usepackage{colortbl}
\usepackage{adjustbox}
\usepackage{algorithm}
\usepackage{algorithmic}
\usepackage{hyperref}
\newif\ifpreprint
\preprinttrue
\ifpreprint
  \usepackage[preprint]{icml2026}
  \hypersetup{pdfsubject={}}  %
\else
  \usepackage{icml2026}
\fi
\makeatletter
\newcommand{\icmlcodelink}[1]{\g@addto@macro\icmlcorrespondingauthor@text{. Code is available at \url{#1}}}
\makeatother
\usepackage{amsmath}
\usepackage{amssymb}
\usepackage{placeins}
\usepackage[capitalize,noabbrev]{cleveref}

\newcommand{\method}{\textsc{Assay}}

\newcommand{\E}{\mathbb{E}}
\newcommand{\Ploc}{P_{\text{loc}}}
\newcommand{\Padm}{P_{\text{adm}}}
\newcommand{\Dcal}{\mathcal{D}}

\newcommand{\Ecal}{\mathcal{E}}

\icmltitlerunning{\textsc{Assay}: Testing Harness Edits Where the Agent Fails}

\begin{document}

\twocolumn[
  \icmltitle{\textsc{Assay}: Testing Harness Edits Where the Agent Fails}

  \ifpreprint
    \icmlsetsymbol{equal}{*}
    \icmlsetsymbol{advising}{$\dagger$}
    \begin{icmlauthorlist}
      \icmlauthor{Yang Meng}{equal,uchicago}
      \icmlauthor{Jiachun Li}{equal,mit}
      \icmlauthor{Qizheng Zhang}{stanford}
      \icmlauthor{Zhenya Liu}{uchicago}
      \icmlauthor{Zhuokai Zhao}{advising,uchicago}
      \icmlauthor{Yuxin Chen}{advising,uchicago}
    \end{icmlauthorlist}
    \icmlaffiliation{uchicago}{University of Chicago, Chicago, IL, USA}
    \icmlaffiliation{mit}{Massachusetts Institute of Technology, Cambridge, MA, USA}
    \icmlaffiliation{stanford}{Stanford University, Stanford, CA, USA}
    \icmlcorrespondingauthor{Yang Meng}{ymeng3@uchicago.edu}
  \else
    \begin{icmlauthorlist}
      \icmlauthor{Anonymous Authors}{anon}
    \end{icmlauthorlist}
    \icmlaffiliation{anon}{Anonymous Institution}
    \icmlcorrespondingauthor{Anonymous Authors}{anon@example.com}
  \fi
  \icmlkeywords{LLM agents, harness evolution, sequential experimentation, paired evaluation, self-evolving agents}
  \vskip 0.3in
]

\ifpreprint\icmlcodelink{https://github.com/ymeng3/assay}\printAffiliationsAndNotice{\icmlEqualContribution\textsuperscript{$\dagger$}Equal advising }\else\printAffiliationsAndNotice{}\fi

\begin{abstract}
Automatic harness evolution improves LLM agents by editing the prompts, tools, memory, and control logic around a frozen model. Each round uses failed trajectories to guide edits and tests whether those edits help, but trajectory outcomes serve neither step well. An outcome does not say where the run went wrong, since it arrives only at the end of the episode; nor does a pass say the edit helped, since a rerun may succeed with the original harness or along a path where the edit never activates. We introduce \method{}, which treats each candidate edit as a hypothesis about
what would happen if the harness intervened at a particular execution state.
\method{} organizes trajectories into a prefix tree to identify states
where successful and failed runs diverge. It then branches from the same state
and conducts paired counterfactual runs with and without the edit. Finally, a sequential test repeats these paired runs on held-out states unseen during
proposal generation and keeps the edit only if it still helps. Across WebShop,
ScienceWorld, AppWorld, and GAIA2 with Qwen3.8-27B and DeepSeek V4.1-Flash, \method{} achieves the highest test score among the evolution methods in all eight
settings we evaluate, on average 5.6 points above the strongest baseline under the same rollout budget.
\end{abstract}

\section{Introduction}\label{sec:intro}

\begin{figure*}[t!]
  \centering
  \includegraphics[width=\textwidth]{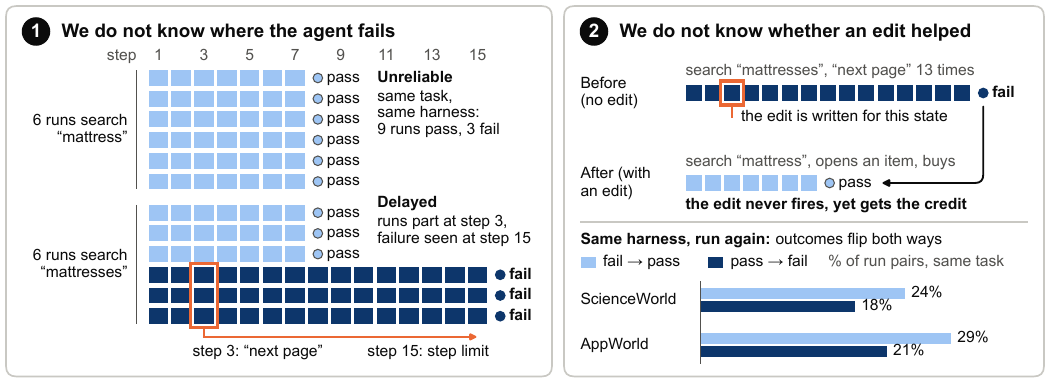}
  \caption{\textbf{Two problems with evolving a harness from trajectory outcomes} (Qwen3.8-27B).
\textbf{(1)~Where does the agent fail?} Twelve runs of one WebShop task: the failing runs part from the passing ones
at step~3 but are labelled failed only at step~15. \textbf{(2)~Did the edit help where it acts?} A re-run can pass
along a path the edit never reaches (top), and re-running the unchanged $H_0$ flips outcomes both ways (bottom).
Details in \cref{app:repeated}.}
  \label{fig:motivation}
\end{figure*}

Automatic harness evolution improves an LLM agent without touching its model: a proposer reads the agent's
trajectories, edits the \emph{harness} (the instructions, tools, memory and control logic around the frozen
model~\citep{yao2023react,shinn2023reflexion,wang2024voyager,yang2024sweagent}), evaluates the candidates, and keeps
the best for the next
round~\citep{lee2026metaharness,lin2026ahe,zhang2025dgm,wang2025hgm,agrawal2025gepa,zhang2025ace,liu2026ssr,wang2026verse,xia2026rrsi}.
Since the harness decides much of what a frozen model can do~\citep{sclar2024quantifying,yang2026betterharnesses},
this line of work has grown quickly. Besides how to write a modification, each round makes two decisions from
execution evidence: \emph{where} the current harness should be changed, and \emph{whether} a candidate change should
be kept. Existing methods make both from trajectory outcomes: which trajectories failed, and whether the score went up.

Recent work has improved both decisions. Some work makes failures more useful to the proposer, through
failure-conditioned recovery~\citep{ji2026sentry}, selection of representative evidence~\citep{liu2026ssr},
execution-grounded attribution~\citep{wang2026verse,chen2026failedtrajectories,zhang2026harnesscompass}, and
clustering of failures before repair~\citep{zhang2026selfharness}.
Other work strengthens the admission decision, with held-out confirmation~\citep{zhu2026chase,wang2026rethinking},
regression~\citep{zhang2026darwinx,xia2026rrsi} or recoverability~\citep{sah2026evoundo} constraints,
uncertainty-aware promotion~\citep{qian2026paretosaddler}, and verifier-based acceptance~\citep{xu2026ucoe}.
These methods change which evidence the proposer sees and how strict the threshold is, but not the evidence itself:
both decisions still rest on trajectory outcomes.

Trajectory outcomes are inadequate evidence for either decision (\cref{fig:motivation}). \textbf{First, a trajectory outcome
does not tell where the agent fails.} Execution is
stochastic~\citep{bjarnason2026randomness,miller2024errorbars,madaan2024variance} and trajectories are noisy and
incomplete~\citep{cemri2025mast,chen2026failedtrajectories}, yet most methods run each task only once and read each failed run on its
own~\citep{agrawal2025gepa,zhang2025ace,yang2026skillopt,liu2026ssr,wang2026verse}: in
\cref{fig:motivation}(1) the unchanged harness passes one WebShop task in 9 of 12 runs, and on ScienceWorld and
AppWorld 44--47\% of failed trajectories fall on tasks that the same harness passes in another run. The outcome is also
delayed: the failing runs part from the passing ones at step~3 but are labelled failed only at the step limit, 12
steps later. \textbf{Second, a trajectory outcome does not tell whether a change helps where it acts.} Under stochastic
execution, a re-run can take a different path, never reach the state the change was written for, and still pass,
and the pass is credited to the change (\cref{fig:motivation}(2), top). In \cref{fig:motivation}(2), bottom, simply re-running the unchanged harness turns
24--29\% of failing tasks into passes and 18--21\% of passing tasks into failures, so selecting by score can select the
candidate whose noise was most favorable~\citep{smith2006optimizer}. Neither line of work states what a candidate
claims, where it acts and what it changes there, and so neither tests it where it acts.

\begin{figure*}[t!]
  \centering
  \includegraphics[width=\textwidth]{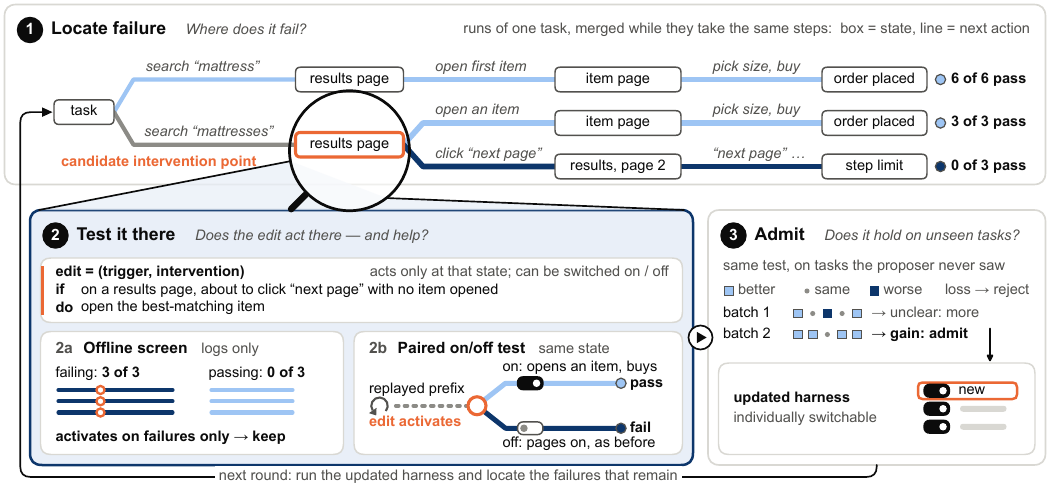}
  \caption{\textbf{One round of \method{}.} \textbf{(1)~Locate:} runs of the current harness are merged into a
  prefix tree; the state where failing runs part from passing ones (under the lens) becomes the case for a candidate
  edit. \textbf{(2)~Test:} the edit is screened offline on the logged runs, then run with and without it from the
  same replayed state. \textbf{(3)~Admit:} surviving edits are tested the same way on unseen tasks in batches, and
  inherited only when the evidence is clear.}
  \label{fig:pipeline}
\end{figure*}

We argue that each candidate should be treated as a \emph{hypothesis}: at a specific execution state, a specific
change raises the chance that the trajectory succeeds. Testing it requires a \emph{location}, the state at which passing and failing runs
of the same harness part, and a \emph{controlled comparison} there, in which parent and candidate act from the same
state and differ only in the change. \method{} instantiates this view in three stages (\cref{fig:pipeline}).
\emph{Locate}: it runs each task multiple times per round, merges the runs into a prefix tree, and ranks failures by the state
at which passing and failing runs part. \emph{Test}: it replays the logged prefix to that state and continues once
with the change and once without, so a pass reached along another path is not credited to the change.
\emph{Admit}: candidates that win locally are inherited only after a sequential test on states the proposer never
saw.

Across WebShop, ScienceWorld, AppWorld and GAIA2, with two models (Qwen3.8-27B and DeepSeek
V4.1-Flash), \method{} returns the best harness among the evolution methods in all eight benchmark--executor settings, on average 5.6 points above
the strongest evolution baseline at the same rollout budget (\cref{tab:main}), while replaying the shared prefix cuts
the tokens per on/off pair by 35--52\%.

\paragraph{Contributions.}
\begin{enumerate}
  \item We identify two failure modes of evolving a harness from trajectory outcomes, which reveal neither where passing
  and failing runs part nor whether a change helps where it acts (\cref{fig:motivation}), and we recast each candidate as a
  hypothesis that must be located at a state and tested there.
  \item We propose \method{}, which locates failures at the states where passing and failing runs of a task part,
  using a prefix tree over multiple runs, and tests each candidate by paired on/off continuations from the state
  where it activates, first in-sample and then sequentially on unseen states.
  \item On four benchmarks with two models, \method{} outperforms harness-evolution baselines within the
  same rollout budget; ablations and an audit against reference effects further support its main design
  choices.
\end{enumerate}

\section{Related Work}\label{sec:related}

\paragraph{Locating failures.}
Harness evolvers turn failures into reflections or rules~\citep{shinn2023reflexion,zhao2024expel}, or cluster and
rank failed trajectories before proposing a
change~\citep{liu2026ssr,wang2026verse,chen2026failedtrajectories}, often with a failure
taxonomy~\citep{cemri2025mast}. Failure-attribution methods look for the step that decided an agent's outcome, in
annotated or replayed trajectories~\citep{zhang2025whowhen,zhang2025agentracer}. Debugging tools have long compared
passing and failing program runs: delta debugging isolates the state where the two runs
diverge~\citep{zeller2002isolating}, and statistical fault localization ranks the conditions that hold more often in
failing runs~\citep{jones2005tarantula,liblit2005scalable}. Harness evolvers usually read each failed run on its own,
so they cannot tell a reproducible failure from an unlucky one, nor the step at which it was decided. We compare the
passing and failing runs of the same task and locate the state where they part.

\paragraph{Testing from intermediate states.}
Restarting from a saved state is a common way to estimate what follows it, both for
exploration~\citep{ecoffet2021first} and for the value of a reasoning
prefix~\citep{luo2024omegaprm,kazemnejad2025vineppo}. Some harness evolvers also verify a change by execution: they
replay failures and perturb steps~\citep{wang2026verse}, run the original and the edited skill
downstream~\citep{shen2026skillalpha}, or reset to a shared state to try each action
family~\citep{zhou2026roboaware}. These checks compare whole runs after a replayed failure or on a downstream task,
not continuations from each state where the edit first acts.
We use restarts to test an edit: from each state where it acts, we run one continuation with the edit and one
without, so a pass reached along another path is not credited to it.

\paragraph{Admitting under noise.}
Agent scores vary from run to run~\citep{bjarnason2026randomness,miller2024errorbars}, so keeping the candidate with
the best search score favors lucky ones~\citep{smith2006optimizer,wang2026rethinking}. \citet{lin2026harnessbenefit}
find that the ability to improve a harness is nearly flat across model tiers, which puts the burden on the procedure
rather than on the proposer. Harness evolvers guard admission with bootstrap support over repeated
runs~\citep{qian2026paretosaddler}, a noise floor from the unchanged harness~\citep{xia2026rrsi}, racing against the
parent~\citep{liu2026ssr}, per-task regression bounds~\citep{zhang2026darwinx} or counterfactual
protocols~\citep{zhu2026chase}. Statistics offers related tools for
racing~\citep{maron1994hoeffding,birattari2002racing,lopezibanez2016irace}, sequential
testing~\citep{wald1945sequential,johari2022alwaysvalid,howard2021timeuniform,lee2008predictive} and holdout
reuse~\citep{dwork2015adaptive,blum2015ladder}. These checks ask whether a gain is real, not whether it comes from
where the candidate acts: a re-run can pass along a path the change never touched. We admit a candidate by a
sequential test on its paired effects at held-out states the proposer never saw.

\section{Method: Hypothesis-Driven Harness Evolution}\label{sec:method}
\begin{figure*}[t]
  \centering
  \includegraphics[width=\textwidth]{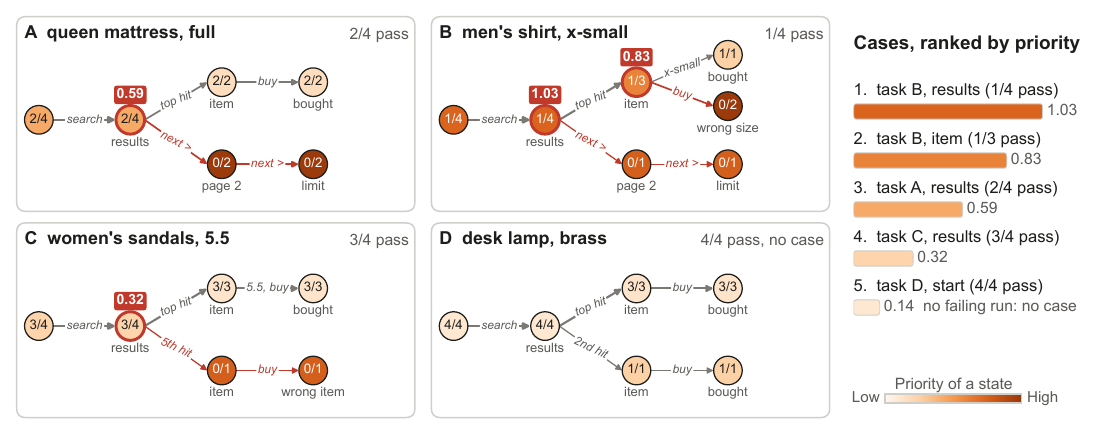}
  \caption{\textbf{Locating failures across tasks.} The runs of each task are merged into a prefix tree; a node
  shows how many runs through it pass and is shaded by its priority (\cref{eq:priority}). Each ringed state, where
  passing and failing runs part, gives a case, ranked across tasks by priority (red tag).}
  \label{fig:rank}
\end{figure*}

\method{} (\cref{fig:pipeline}) runs harness evolution as a sequence of experiments. Each round locates the states
where passing and failing runs of a task part (\cref{sec:method:diagnosis}), tests each candidate by paired
continuations from the state where it activates (\cref{sec:method:paired}), and admits the candidates that win
locally only after a sequential test on unseen states (\cref{sec:method:confirmation}).

\subsection{Problem Setup}\label{sec:method:setup}
A frozen executor interacts with an environment through a harness $H$: the agent loop of the starting harness $H_0$
plus the \emph{edits} admitted so far. Running the agent once on a task, a \emph{rollout},
produces a \emph{trajectory}: the sequence of its observations and actions, which ends in success or failure. Each edit
is an \emph{intervention} $\delta=(c,a)$ with a \emph{trigger} $c$ and an \emph{action} $a$. The trigger reads the executed prefix of a
trajectory; the action changes what the agent sees or does next, for example by adding a note, blocking an action or
rewriting an observation. Evolution admits edits one round at a time, producing $H_0\to H_1\to\cdots$.
Evolution uses two task sets: the discovery tasks (in-sample), whose trajectories are the only ones the proposer ever
sees, and the validation tasks (held-out), used only for admission. The proposer is the executor model itself, so
no gain comes from a stronger model's knowledge. The proposer prompt and pseudocode are in \cref{app:method}.

\paragraph{Candidates as hypotheses.} Let $s$ denote an execution state, that is, the executed prefix of a
trajectory, and $Y\in\{0,1\}$ the trajectory's outcome. For a harness $H$ and a candidate edit $\delta$, the effect of $\delta$
at $s$ is
\begin{equation}
  \Delta_\delta(s)=\Pr\big[Y=1\mid s,\,H^{\delta}\big]-\Pr\big[Y=1\mid s,\,H\big],
  \label{eq:effect}
\end{equation}
where both terms continue the trajectory from $s$: one with $\delta$ added to $H$, one without. This effect matters
only where the trigger activates. Let $F_\delta$ be the distribution of the state at which $\delta$ first activates,
taken over the trajectories of $H$ in which it activates at all. A candidate is the hypothesis that $\delta$ raises the
chance of success \emph{on average} over these states,
\begin{equation}
  \bar\Delta_\delta=\E_{s\sim F_\delta}\big[\Delta_\delta(s)\big]>0,
  \label{eq:avgeffect}
\end{equation}
together with the mechanism $m$ that the proposer gives for it. The hypothesis does not claim that $\delta$
helps at every state: it may hurt at some, and a single observed regression does not refute it. What is tested is
the average net gain. The mechanism $m$ guides proposal and screening but is not itself tested: a positive
estimate shows that $\delta$ raises the chance of success where it acts, not that it does so through $m$.

\subsection{Locate: Where Passing and Failing Runs Part}\label{sec:method:diagnosis}
For each discovery task (\cref{fig:pipeline}, panel~1), we merge the trajectories of the current harness across all
seeds into a prefix tree. Each node is an executed prefix, represented by an action and the first 200 characters
of its observation. If $w_v$ passing and $l_v$ failing trajectories go through node $v$, the node carries the
posterior $p_v\sim\mathrm{Beta}(1+w_v,1+l_v)$ on success from that state, with mean $\mu_v$ and standard deviation
$\sigma_v$. The posterior distinguishes a state that consistently fails from one whose outcome varies or that is rarely
visited.

We rank nodes by how much failure they hold and how uncertain they remain:
\begin{equation}
  \mathrm{priority}(v)=\frac{g_v^2}{h_v+\lambda}+\kappa\,\sigma_v,\qquad \lambda=0.25,\ \kappa=0.5.
  \label{eq:priority}
\end{equation}
with $g_v=\mu_v-1$ and $h_v=\mu_v(1-\mu_v)$. The first term, the Newton gain of gradient
boosting~\citep{friedman2001greedy,chen2016xgboost}, is large where failure is frequent and consistent; the second
keeps uncertain nodes in view.

\begin{figure*}[t]
  \centering
  \includegraphics[width=\textwidth]{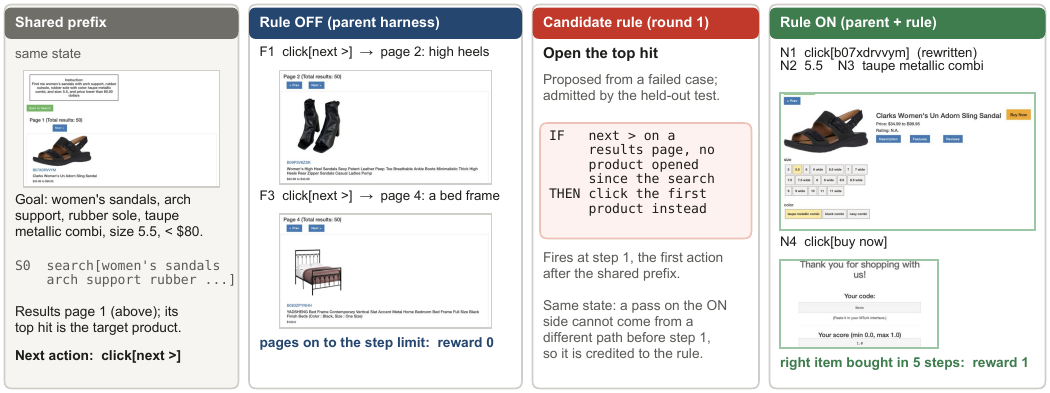}
  \caption{\textbf{One on/off pair} (WebShop). Both
  continuations start from the same replayed state (first column). With the rule off, the agent
  pages on until the step limit (second column); with the rule on, its first action is rewritten to open the top hit,
  and it buys the target item (last column).}
  \label{fig:onoff}
\end{figure*}

A \emph{case} pairs a failing trajectory with the passing trajectory of the same task that shares the longest prefix
with it. The node where the two runs part is the state the case's hypothesis will be about, and the case takes
that node's priority; a failing trajectory with no passing run to compare against keeps half its priority.
\Cref{fig:rank} illustrates the ranking. The proposer receives the top 20 cases by priority (at most two per
task), plus one case for every task that passes under one seed and fails under another. The proposer first writes a diagnosis and then at most
two edits. Each edit must compile and, when replayed offline, must activate on the failing trajectory
but not on its closest passing run; violations are returned to the proposer for up to two revisions. Because
triggers may read only the executed prefix, an edit cannot use information the agent does not have at that
step. The output is a set of candidates $\{(\delta_i,m_i,\Ecal_i)\}$, each paired with the case $\Ecal_i$ that
motivated it.

\subsection{Test: An Intervention at the State}\label{sec:method:paired}
\begin{table*}[t]
\caption{Test results of the harness each method returns; best result per column in bold, second best underlined.}
\label{tab:main}
\centering\small
\setlength{\tabcolsep}{5pt}
\begin{tabular}{@{}l cc cc cc cc@{}}
\toprule
 & \multicolumn{2}{c}{WebShop} & \multicolumn{2}{c}{ScienceWorld} & \multicolumn{2}{c}{AppWorld} & \multicolumn{2}{c}{GAIA2} \\
\rowcolor{gray!15}
 & \multicolumn{2}{c}{\footnotesize Success (\%) $\uparrow$} & \multicolumn{2}{c}{\footnotesize Score (0--100) $\uparrow$} & \multicolumn{2}{c}{\footnotesize Success (\%) $\uparrow$} & \multicolumn{2}{c}{\footnotesize Success (\%) $\uparrow$} \\
\cmidrule(lr){2-3}\cmidrule(lr){4-5}\cmidrule(lr){6-7}\cmidrule(lr){8-9}
Method & 27B & V4.1-Flash & 27B & V4.1-Flash & 27B & V4.1-Flash & 27B & V4.1-Flash \\
\midrule
$H_0$ (starting harness)            & 15.5 & 39.0 & 74.1 & 81.2 & 14.0 & 40.3 & 45.9 & 52.8 \\
Hand-written reference              & 16.8 & 24.5 & 41.6 & 21.7 & 57.3 & \underline{82.1} & 45.6 & 55.0 \\
\midrule
GEPA~\citep{agrawal2025gepa}        & 41.0 & \underline{53.5} & 82.7 & 82.6 & 65.8 & 69.0 & 43.4 & \underline{57.5} \\
SkillOpt~\citep{yang2026skillopt}   & 45.1 & 50.1 & \underline{85.2} & \underline{89.3} & \underline{68.2} & 78.0 & \underline{49.7} & 53.1 \\
Meta-Harness~\citep{lee2026metaharness} & \underline{51.5} & 50.8 & 81.0 & 85.4 & 60.1 & 69.6 & 43.4 & 53.1 \\
Best-of-N                           & 45.3 & 45.6 & 82.5 & 86.3 & 56.3 & 75.3 & 45.9 & 54.7 \\
\midrule
\method{} (ours)                    & \textbf{60.0} & \textbf{58.6} & \textbf{89.2} & \textbf{92.4} &
   \textbf{78.6} & \textbf{83.1} & \textbf{54.5} & \textbf{62.3} \\
\bottomrule
\end{tabular}
\end{table*}

\textbf{Offline Screen} Before any new execution (\cref{fig:pipeline}, panel~2), we replay each
candidate's trigger over the logged in-sample trajectories to see where it
would act (this requires no model calls). We rank candidates by two
criteria: how consistently they activate on failing rather than passing
runs of the same task, and how many failing trajectories they reach while
sparing passing ones. We drop near-duplicates and advance about eight
candidates per round (see \cref{app:tests} for the formulas and quotas).

The screen checks whether a candidate acts where its hypothesis suggests
it should. The intuition is that an edit can change an outcome only where
it acts. If a candidate activates on a failing run but leaves a passing
run of the same task untouched, it targets a difference between the two
runs even though both face the same task difficulty. A candidate that
reaches many failures and few passes has more failures it could turn into
passes and fewer successes it could disrupt.

\textbf{Paired ON/OFF Test} Whether a candidate helps where it acts is tested by intervention, which estimates
\cref{eq:effect} directly at sampled states. A candidate can change a trajectory only from the step $k$ at which its
trigger first activates. We therefore re-create the state $s$ at step $k$ by replaying the logged prefix, and run
two continuations from it: one with
$\delta$ and one without. The pair gives $D=Y^{\text{on}}-Y^{\text{off}}\in\{-1,0,+1\}$, which we call a
\emph{rescue}, a \emph{regression} or \emph{no change}; \cref{fig:onoff} shows a rescue. This design has two
benefits. First, the two arms share the path up to $s$ and differ only in $\delta$, so a pass reached along a path
on which $\delta$ never acts cannot be credited to it; re-running the whole task has exactly this confound
(\cref{fig:motivation}). Second, because the prefix is replayed rather than executed, a pair costs only its two
continuations. Candidates that act from the first step are tested as paired whole trajectories on the same tasks.

Each candidate that passes the screen is tested at up to 20 of its activation states in the in-sample trajectories,
with two pairs per state; a candidate whose mean effect is not positive after 10 states is stopped. At each tested
state $s\in\mathcal S$, we place an independent Beta posterior $p^a_s$ on the success rate of each arm
$a\in\{\text{on},\text{off}\}$. The test reports
\begin{equation}
  \Ploc=\Pr\Big[\tfrac{1}{|\mathcal S|}\textstyle\sum_{s\in\mathcal S}\big(p^{\text{on}}_s-p^{\text{off}}_s\big)>0\Big],
  \label{eq:local}
\end{equation}
the posterior probability that the average effect over the tested states is positive. It also reports $\bar a$,
the observed difference in success rate between the two arms (\cref{eq:abar}). $\bar a$ is the point estimate of $\bar\Delta_\delta$ and measures how large the effect is; $\Ploc$ measures how
certain its sign is. A candidate proceeds to admission if $\Ploc\ge0.9$, $\bar a>0$ and it has at least four states.
\Cref{app:tests} gives both statistics in full.

\subsection{Admit: A Sequential Test on Unseen States}\label{sec:method:confirmation}
A candidate that passes the local test has shown that it works on in-sample states, but not that its effect holds
elsewhere. Admission therefore tests \cref{eq:avgeffect} again, this time on the held-out tasks
(\cref{fig:pipeline}, panel~3); at most three candidates per round enter it, in order of $\Ploc$. Its held-out states are
found offline by replaying its trigger over the logged held-out trajectories of $H_t$: one per task where the
trigger first activates, and each is tested with one on/off pair. With $n_{10}$ rescues and $n_{01}$ regressions among $n$ pairs,
\begin{equation}
  \Padm=\Pr\big[\pi_{10}>\pi_{01}\big],
  \label{eq:gate}
\end{equation}
the posterior probability that the average net gain on held-out states is positive. Unlike the local test, the gate runs one pair per state to spread its budget over more
unseen states. With one pair, each arm's per-state posterior is dominated by its prior, so the gate instead places a
Dirichlet posterior on each pair's joint outcome: as in McNemar's test~\citep{mcnemar1947}, whether the effect is
positive then depends only on the rescues and regressions (\cref{app:tests}). A candidate is admitted if $\Padm\ge0.9$,
$\bar a=(n_{10}-n_{01})/n>0$ and $n\ge4$.

How much evidence a decision needs varies by candidate: a large effect, helpful or harmful, is clear after a few
states, while a small one needs many. Rather than test every candidate on a fixed number of states, we therefore
check the admission rule after every batch of five, against a plan of 20, and stop once the predictive probability
that the rest of the plan would change the decision falls below 1\%~\citep{lee2008predictive}. A candidate still
undecided at the plan may be extended, up to 120 states (\cref{app:tests}). This is a Bayesian decision rule and does not control a frequentist error rate; \cref{sec:exp:decisions} measures its errors against reference effects.

Every candidate that passes is admitted, $H_{t+1}=H_t\cup\{\delta\}$; if none passes, $H_{t+1}=H_t$. Edits admitted
in the same round are tested separately against $H_t$; their joint effect is reflected only in the next round, which
builds its tree from fresh trajectories of $H_{t+1}$.

\section{Experimental Evaluation}\label{sec:experiments}
\begin{figure*}[t]
  \centering
  \includegraphics[width=\textwidth]{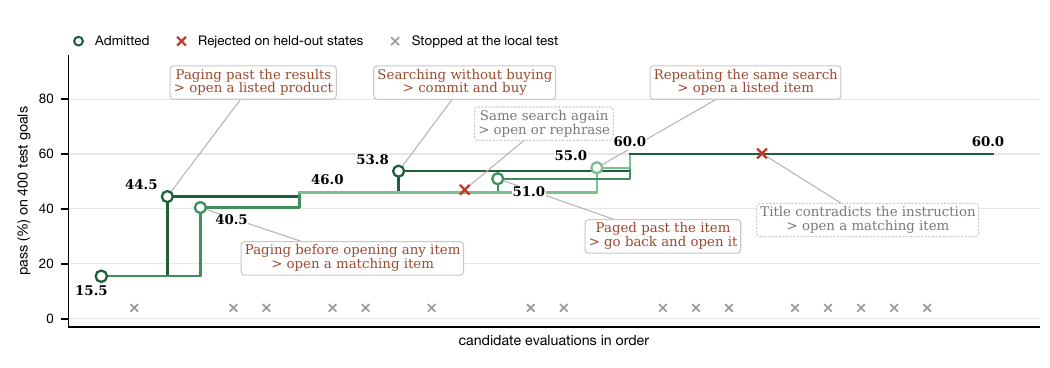}
  \caption{\textbf{The decisions of an evolution run} (WebShop, Qwen3.8-27B). }
  \label{fig:decisions}
\end{figure*}

\subsection{Experimental Setup}\label{sec:exp:setup}
\textbf{Benchmarks and models.} We evaluate on four interactive agent benchmarks: web shopping by search and clicks (WebShop~\citep{yao2022webshop}), simulated science experiments by text
commands (ScienceWorld~\citep{wang2022scienceworld}), app tasks solved by writing API code
(AppWorld~\citep{trivedi2024appworld}) and multi-app assistant scenarios by tool calls (GAIA2~\citep{are2025gaia2}).
The executors are Qwen3.8-27B and DeepSeek V4.1-Flash, both frozen. Each benchmark has a discovery and a validation
set, which are all a search method may use, and a test set that no method sees during search (400, 224, 168 and
160 tasks). We report the success rate on WebShop, AppWorld and GAIA2 (decided by the benchmark's judge on GAIA2) and
the mean score (0--100) on ScienceWorld. Set sizes, step limits, output limits and sampling temperatures are in
\cref{app:setup}.

\textbf{Protocol.} Within a benchmark all methods start from the same harness $H_0$, a plain observe--act loop,
use the executor model as their proposer, and search under the same budget of executor rollouts (2{,}000;
1{,}400 on GAIA2), to which every executed rollout is charged; the constants of \method{} are in \cref{tab:constants}. A method returns the harness it holds when the
budget is spent or its next round would exceed it; that harness is evaluated twice on the test set, and we report the mean.

\textbf{Baselines.} We compare against methods that differ in what they may edit and how they use execution
experience. GEPA~\citep{agrawal2025gepa} evolves the instruction prompt from minibatches of trajectories, keeping a
Pareto front of candidates; SkillOpt~\citep{yang2026skillopt} evolves a skill document from scored rollouts,
accepting an edit only if it improves a selection set; Meta-Harness~\citep{lee2026metaharness} rewrites the whole
harness source from the code, scores and trajectories of all previous candidates.
Best-of-N uses our proposer to write $N$ independent single edits and returns the one that scores best on the
discovery tasks. We also report $H_0$
and a hand-written reference, the published agent of each benchmark. Details are in \cref{app:setup,app:protocol}.

\subsection{Main Results}\label{sec:exp:main}
\Cref{tab:main} reports the test result of the harness each method returns. Under the same rollout budget, \method{}
returns the best harness among the evolution methods in all eight benchmark--executor cells, ahead of the strongest
baseline in each cell by 3.1 to 10.4 points (5.6 on average), and it spends fewer rollouts than every baseline in
seven of the eight settings (\cref{sec:exp:efficiency}). No baseline is consistently the strongest: SkillOpt is the
strongest baseline on ScienceWorld and AppWorld, GEPA or Meta-Harness on WebShop, and SkillOpt or GEPA on GAIA2.
Best-of-N, which draws single edits from our proposer on the same cases but does not test them, trails \method{} by
6.1 to 22.3 points (10.7 on average): the proposer alone does not account for the gain. The gains over $H_0$ are
largest on WebShop and AppWorld ($+19.6$ to $+64.6$ points), where $H_0$ is weakest; they are smaller on
ScienceWorld ($+11.2$ and $+15.1$), where $H_0$ already scores 74 and 81, and on GAIA2 ($+8.6$ and $+9.5$), where no
baseline gains more than 4.7 points over $H_0$. The hand-written reference, run as published under our frozen runner
(\cref{app:protocol}), is below \method{} in every cell.

\subsection{Analysis and Ablation}\label{sec:exp:decisions}\label{sec:exp:ablation}
We examine the two decisions of each round, where to change the harness and whether to keep a change.
\Cref{tab:components} groups the ablation variants by the decision they change. Each replaces one stage of \method{},
keeps everything else including the proposer.

\begin{figure}[t]
  \centering
  \includegraphics[width=\columnwidth]{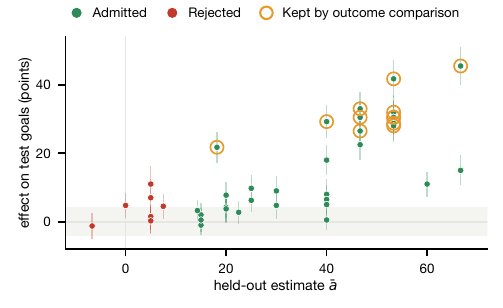}
  \caption{\textbf{Held-out estimates against test effects.} The 42 WebShop candidates that passed the local test;
  y-axis: each candidate's paired effect on the 400 test goals. Bars: 95\% intervals; grey: within 4 points of zero.}
  \label{fig:tests}
\end{figure}

\begin{table}[t]
\caption{Ablation with Qwen3.8-27B. Each variant changes one stage of \method{} and runs one round; in parentheses,
the relative change against \method{}.}
\label{tab:components}
\centering\small
\setlength{\tabcolsep}{3pt}
\begin{adjustbox}{max width=\columnwidth}
\begin{tabular}{@{}lrr@{}}
\toprule
 & WebShop & ScienceWorld \\
\rowcolor{gray!15}
 & {\footnotesize Success (\%) $\uparrow$} & {\footnotesize Score (0--100) $\uparrow$} \\
\midrule
$H_0$ & 15.5 & 74.1 \\
\method{} & \textbf{60.0} & \textbf{89.2} \\
\midrule
\multicolumn{3}{@{}l}{\emph{Where to change}} \\
\, w/o tree, random failures & 47.0 {\footnotesize \textcolor{red!55!black}{($-$21.7\%)}} & 80.2 {\footnotesize \textcolor{red!55!black}{($-$10.1\%)}} \\
\, w/o tree, single run & 15.3 {\footnotesize \textcolor{red!55!black}{($-$74.5\%)}} & 75.4 {\footnotesize \textcolor{red!55!black}{($-$15.5\%)}} \\
\midrule
\multicolumn{3}{@{}l}{\emph{Whether to keep}} \\
\, whole trajectories, no replay & 50.1 {\footnotesize \textcolor{red!55!black}{($-$16.5\%)}} & 82.3 {\footnotesize \textcolor{red!55!black}{($-$7.7\%)}} \\
\, score before vs.\ after & 53.4 {\footnotesize \textcolor{red!55!black}{($-$11.0\%)}} & 84.2 {\footnotesize \textcolor{red!55!black}{($-$5.6\%)}} \\
\, fixed-size held-out test & 57.0 {\footnotesize \textcolor{red!55!black}{($-$5.0\%)}} & 85.1 {\footnotesize \textcolor{red!55!black}{($-$4.6\%)}} \\
\bottomrule
\end{tabular}
\end{adjustbox}
\end{table}

\begin{figure*}[t]
  \centering
  \includegraphics[width=\textwidth]{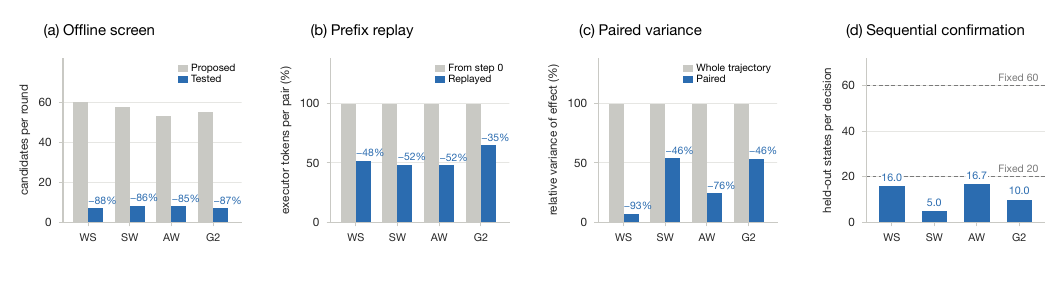}
  \caption{\textbf{Where the evaluation budget is saved}, per benchmark (WS / SW / AW / G2).
  \textbf{(a)}~Proposals per round and candidates tested. \textbf{(b)}~Executor tokens per on/off pair with the prefix
  replayed, relative to running from step~0. \textbf{(c)}~Variance of the effect estimate, relative to a whole-trajectory
  comparison. \textbf{(d)}~Held-out states per sequential decision; dashed: fixed tests.}
  \label{fig:efficiency}
\end{figure*}

\begin{table}[t]
\caption{Executor rollouts spent in search, 27B / V4.1-Flash.}
\label{tab:cost}
\centering\footnotesize
\setlength{\tabcolsep}{3pt}
\begin{adjustbox}{max width=\columnwidth}
\begin{tabular}{@{}l cccc@{}}
\toprule
Method & WebShop & ScienceWorld & AppWorld & GAIA2 \\
\midrule
GEPA                                & 1{,}860 / 1{,}920 & 1{,}993 / 1{,}970 & 1{,}965 / 1{,}950 & 1{,}343 / 1{,}361 \\
SkillOpt                            & 2{,}000 / 1{,}920 & 1{,}926 / 1{,}935 & 1{,}994 / 1{,}994 & 1{,}395 / 1{,}400 \\
Meta-Harness                        & 1{,}952 / 1{,}950 & 1{,}590 / 1{,}950 & 1{,}930 / 1{,}932 & 1{,}386 / 1{,}388 \\
Best-of-N                           & 1{,}592 / 1{,}952 & 1{,}352 / 1{,}712 & 1{,}752 / 1{,}932 & 1{,}236 / 1{,}311 \\
\method{} (ours)                    & 1{,}250 / 1{,}330 & 1{,}477 / 1{,}682 & 1{,}651 / 1{,}262 & 1{,}207 / 1{,}232 \\
\bottomrule
\end{tabular}
\end{adjustbox}
\end{table}

\textbf{Where to change.} We compare two variants with \method{}. The first removes the tree: the proposer receives
failed trajectories sampled at random instead of the ranked cases, and each task is run several times as before. It
still writes candidates that pass the tests, but only two are admitted, and success on WebShop falls from 60.0\% to
47.0\%. The second also runs each task once: one of 53 candidates survives the screen, none reaches the held-out test,
and the harness stays at the level of $H_0$ (15.3\%). The tree ranks a state by how consistently runs through it
fail (\cref{fig:rank}): a task that mostly passes, such as task~C, ranks low, and one whose runs fail through the same
state, such as task~B, ranks high. Random sampling draws failures from both kinds of task alike, including failures that a
rerun of the same task would not repeat, and these leave the proposer little to fix. Repeated runs and the
ranking of cases are what make the proposer's candidates testable.

\textbf{Whether to keep.} We compare three variants that keep the tree, the proposer and the screen and change only
how candidates are tested. The first runs both tests on whole trajectories from step~0, paired by task, instead of
from the replayed state: it admits three weaker edits, and success reaches 50.1\%. The second replaces the held-out
test by the change in whole-trajectory score before and after the edit and reaches 53.4\%. The third keeps both tests
but decides admission after a fixed 20 states, which spends more held-out rollouts per decision and cannot extend a
test that is still undecided. It reaches 57.0\%.

\textbf{Effect of controlled comparison.} Testing an edit where it acts keeps far more of the edits that help than
comparing outcomes. \Cref{fig:tests} shows this, decision by decision, for the second variant: each of the 42 WebShop
candidates that reached the held-out test is plotted against its paired effect on the 400 test goals. At the same
number of rollouts, the held-out test admits 27 of the 31 edits with a significant positive effect. Comparing
whole-trajectory success before and after the edit admits only 12 (rings), all with effects above 20 points. An edit
acts in only some trajectories, and the others add noise that hides smaller effects. The cost is precision: the held-out test also admits 6 of
the 11 edits without effect, though none of the 42 has a significant negative effect. End to end, admitting by
outcomes reaches 53.4\% against 60.0\% (\cref{tab:components}).

\textbf{Case study.} We follow the first edit admitted in \cref{fig:decisions}: on a task asking
for a men's dress shirt in bright aqua blue, both runs of $H_0$ fail. In the one the proposer sees, the target is the
first search result, but the agent clicks ``next~$>$'' and pages on until the step limit. Since no run of the task
passes, its states rank high, and the run becomes a case. From it, the proposer writes a rewrite: when the agent is
about to leave a results page without opening any product, the harness opens a listed product instead and tells the
agent to check its options and price. Tested from the states where it acts, the edit turns failures into passes, in-sample and on held-out states, and is admitted (\cref{fig:onoff} shows a pair for an edit of the same
kind). Added to $H_0$, it raises test success from 15.5\% to 44.5\%. A later edit of another kind, a note shown at every
step once the agent has searched several times without buying, raises test success from 46.0\% to 53.8\%
(\cref{fig:decisions}).

\subsection{Cost and Efficiency}\label{sec:exp:efficiency}

\textbf{Search cost.} \Cref{tab:cost} counts the executor rollouts spent in search, the test evaluation excluded.
All methods share the budget (2{,}000 rollouts; 1{,}400 on GAIA2; charging rules in \cref{app:setup}). \method{}
spends fewer rollouts than every baseline in seven of the eight settings. Tokens spent in search are in \cref{tab:tokens}.

\textbf{Where the cost is saved.} Four mechanisms keep the cost low (\cref{fig:efficiency}; range over
benchmarks). (1)~The offline screen, which replays triggers over the logs, removes
85--88\% of the valid proposals before any rollout is spent. (2)~Prefix replay, which executes only the
continuation, saves 35--52\% of the executor tokens per on/off pair, more the later the edit activates.
(3)~Pairing, which starts both arms where the edit activates, removes the noise of the trajectories it never
touches: the variance of the effect estimate falls to 0.07--0.54 of a whole-trajectory comparison.
(4)~Sequential admission stops early on clear candidates and extends undecided ones; against a fixed 20-state test
it uses fewer states and admits more edits that help.

\section{Conclusion and Limitations}\label{sec:conclusion}

\paragraph{Conclusion.}Each round of harness evolution decides where to change the harness and whether to keep a change, yet trajectory
outcomes answer neither. \method{} treats each candidate as a hypothesis: it locates the state at which passing and
failing runs part, using a prefix tree over multiple runs, and tests the candidate by paired on/off continuations
from the states where it acts, first in-sample and then sequentially on unseen states.

\paragraph{Limitations.} \method{} tests candidates but does not make them better: when no proposal captures what
an expert would write, a reliable test can only reject. It is also less suited to environments that cannot be
restored from a logged prefix.

\ifpreprint
\section*{Acknowledgements}

We gratefully acknowledge the support of the U.S. National Science Foundation via grants IIS-2332475, IIS-2543755, ITE-2607613, and
the NSF Simons AI-Institute for the Sky (SkAI) via grants NSF AST-2421845 and Simons
Foundation MPS-AI00010513.
\fi

\bibliography{references}
\bibliographystyle{icml2026}

\newpage
\appendix
\onecolumn
\section{Method Details}\label{app:method}

\subsection{Constants}
\begin{table}[h]
\caption{Constants of \method{} as run in the formal round. Discovery sizes and budgets are per benchmark
(\cref{tab:setup}); the rest are shared.}
\label{tab:constants}
\centering\small
\begin{tabular}{@{}l p{0.8\textwidth}@{}}
\toprule
Stage & Setting \\
\midrule
Discovery & in-sample: discovery tasks; held-out: validation tasks; 2--4 seeds per round, fresh each round \\
Tree node & action $+$ first 200 characters of observation; $\mathrm{Beta}(1+w_v,1+l_v)$ \\
Priority & \cref{eq:priority} with $\lambda=0.25$, $\kappa=0.5$; cases without a closest passing run at half priority \\
Cases & top 20 by priority ($\le2$ per task) $+$ one mixed case per task with a win and a loss \\
Proposer & case shown as shared steps, then both continuations; diagnosis, then $\le2$ edits per case; offline self-check; $\le2$ revisions \\
Screen & de-duplicate (same kind, Jaccard $\ge0.8$); top 4 by \cref{eq:within} $+$ top 4 by $V$ ($\rho=0.5$, $c=0.2$)
  among those activating on $\le5\%$ of wins $+\le3$ acting at every step \\
Local test & $\le20$ activation states $\times$ 2 paired continuations; stop after 10 states if mean effect $\le0$; \cref{eq:local} \\
To admission & $\Ploc\ge0.9$, $\bar a>0$, $\ge4$ states; $\le3$, highest $\Ploc$ first \\
Gate & batches of 5 states, 1 paired continuation each; plan 20; \cref{eq:gate}; admit if $\Padm\ge0.9$, $\bar a>0$, $\ge4$ states \\
Predictive stop & 2{,}000 completions of the plan; stop if $P_1\ge0.99$ \\
Boundary & $\Padm\in[0.5,0.9)$ or $<4$ states at plan end $\Rightarrow$ continue while $\bar a\ge0.10$, reserve tasks, $\le120$ states \\
\bottomrule
\end{tabular}
\end{table}

\subsection{One Round in Pseudocode}\label{app:algo}
\begin{algorithm}[h]
\caption{One round of \method{}}
\label{alg:round}
\begin{algorithmic}[1]
\REQUIRE harness $H_t$; in-sample tasks $\Dcal_{\text{in}}$ and held-out tasks $\Dcal_{\text{ho}}$; proposer (the executor model)
\STATE Run $H_t$ on $\Dcal_{\text{in}}$ and $\Dcal_{\text{ho}}$ under 2--4 seeds; keep the logs $L_{\text{in}}$ and $L_{\text{ho}}$
\STATE \textbf{Locate:} merge the runs of each task in $L_{\text{in}}$ into a prefix tree; score every node by \cref{eq:priority}
\STATE Form cases (a failing run, its closest passing run, the node where they part); keep the top 20 ($\le2$ per task) and the mixed cases
\STATE For each case, the proposer writes a diagnosis and $\le2$ edits $(\delta,m)$; each must compile and, replayed offline, activate on the failing run and not on its passing run
\STATE \textbf{Screen:} replay every trigger over $L_{\text{in}}$; rank by \cref{eq:within} and $V$; keep about eight
\FOR{each kept candidate $\delta$}
  \STATE \textbf{Local test:} at $\le20$ states of $L_{\text{in}}$ where $\delta$ first activates, replay the prefix and run 2 on/off pairs; stop after 10 states if the mean effect is $\le0$; compute $\Ploc$ (\cref{eq:local}) and $\bar a$ (\cref{eq:abar})
\ENDFOR
\STATE Send to admission the $\le3$ candidates with $\Ploc\ge0.9$, $\bar a>0$ and $\ge4$ states, highest $\Ploc$ first
\FOR{each sent candidate $\delta$}
  \STATE Queue the states of $L_{\text{ho}}$ where $\delta$ first activates, one per task, in a random order fixed in advance
  \REPEAT
    \STATE Take the next 5 states; at each, replay the prefix and run one on/off pair
    \STATE Update $\Padm$ (\cref{eq:gate}) and $\bar a$; simulate the rest of the 20-state plan and compute $P_1$
  \UNTIL{$P_1\ge0.99$, or the plan is reached off the boundary, or (on the boundary) $\bar a<0.10$ or 120 states}
  \STATE Admit $\delta$ if $\Padm\ge0.9$, $\bar a>0$ and it has $\ge4$ states
\ENDFOR
\STATE $H_{t+1}\gets H_t\cup\{\text{admitted candidates}\}$
\end{algorithmic}
\end{algorithm}

\subsection{Proposer Prompt}\label{app:prompt}
The proposer receives one case per call. Below is the WebShop prompt, abridged: bracketed text stands for parts that
are filled in from the case or are long lists; everything else is verbatim.

\begin{quote}\small
\textbf{System.} You review logs of an LLM agent (a model like yourself) shopping on WebShop, a text-only web store:
it must find and buy the one product that matches an instruction (attributes, options, price limit), seeing only page
text and the list of clickable buttons. You find the step and the mechanism that made a run fail, and you write
small, general detector programs that let the harness warn or stop the agent at the right moment in future runs.

\textbf{1. The harness.} An LLM agent (27B) shops on WebShop, a simulated text-only web store with 1000 products.
[How the agent acts: one \texttt{search[query]} or \texttt{click[button text]} per step; what it sees; the 15-step
budget; how the reward is computed.] You can add a HARNESS RULE: a detector \texttt{detect(view)} plus a short NOTE.
The harness evaluates the detector during future episodes (of any instruction) and, when it fires, shows the note to
the agent.

\textbf{2. What the detector sees (hard rule).} \texttt{detect} receives only this \texttt{view} [schema of the
executed prefix]. HARD RULE: detect sees nothing but \texttt{view}; it must be decidable from the prefix observed so
far. It cannot see the agent's reasoning, outputs beyond their first 200 characters, the task id, the outcome, the
goal's hidden attribute list, the reward, or anything that happens later in the episode.

\textbf{3. Kinds.} [The kinds of intervention, e.g.\ a note shown once, a note shown at every step, a one-time block of
the pending action, a guard, a rewrite of the pending action.]

\textbf{4. The case.} Task instruction: [\dots] [Definition of the reward $G$.] FAILED run: [outcome]. SUCCESSFUL run
of the same task: [outcome]. [Steps identical in both runs, shown once; then the failed run and the successful run
from the fork on.]

\textbf{5. What to write.} First, in at most 3 sentences: the decisive step of the failed run (the step after which the
failure was fixed in place and never corrected) and the mechanism (what went wrong and why). Then write 2 different
candidate rules. Each candidate must: fire on the failed run at or before its decisive step and must NOT fire
anywhere on the successful run; be GENERAL: fire whenever the same mechanism is about to happen on other tasks too
[\dots]; have a NOTE (20..600 chars) that is factual and actionable [\dots]. It must NOT contain the solution of this
task. Each candidate is checked automatically by replaying the run(s) above through it [\dots]. If a check fails you
get the exact reason back and can fix the candidate.

\textbf{6. Output format.} [The decisive step and mechanism, then for each candidate: NAME, KIND, CLASS, HYPOTHESIS (the
mechanism, and why the note helps), and a Python block with \texttt{NOTE} and \texttt{def detect(view)}; a format
example on an unrelated mechanism.]
\end{quote}

\subsection{Test and Admission Statistics}\label{app:tests}
\paragraph{Offline screen.} Let $\phi_e=1$ if a candidate's trigger activates anywhere in logged trajectory $e$. The
\emph{within-task contrast} asks whether the candidate activates on the failing rather than the passing trajectory of
the same task: over all pairs $(w,l)$ of a passing and a failing trajectory of one task,
\begin{equation}
  G_{\text{within}}=\frac{C^2}{2n+8},\qquad C=\textstyle\sum_{(w,l)}\big(\phi_l-\phi_w\big),\qquad
  n=\big|\{(w,l):\phi_l\neq\phi_w\}\big|,
  \label{eq:within}
\end{equation}
set to zero when $C\le0$; this is the split gain of a pairwise logistic loss at margin zero ($g=-\tfrac12$,
$h=\tfrac14$, $\lambda=1$). The \emph{coverage value} $V=\rho\,n^{-}-c\,n^{+}$ counts the failing ($n^{-}$) and
passing ($n^{+}$) trajectories on which the candidate activates, with $\rho=0.5$ and $c=0.2$ the prior probabilities that
an activation repairs a failure and breaks a pass. Of two candidates of the same kind whose activation sets overlap
by Jaccard $\ge0.8$, the one with lower $G_{\text{within}}$ is dropped. The top four by $G_{\text{within}}>0$
proceed, then the top four by $V>0$ among candidates that activate on at most 5\% of passing trajectories, and up to
three candidates that act at every step, for which activation counts carry no information.

\paragraph{Local test.} Let $\mathcal S$ be the tested states, $\mathcal T$ the tasks they come from and
$\mathcal S_t$ the tested states of task $t$. At state $s$, arm $a\in\{\text{on},\text{off}\}$ passes in $w^a_s$ of
its $r_s=2$ continuations; its observed success rate is $\bar y^a_s=w^a_s/r_s$ and its posterior success rate is
$p^a_s\sim\mathrm{Beta}(1+w^a_s,\,1+r_s-w^a_s)$, independently across arms and states. $\Ploc$ is \cref{eq:local},
computed by Monte Carlo over the posteriors, and
\begin{equation}
  \bar a=\tfrac{1}{|\mathcal T|}\textstyle\sum_{t\in\mathcal T}\tfrac{1}{|\mathcal S_t|}\sum_{s\in\mathcal S_t}\big(\bar y^{\text{on}}_s-\bar y^{\text{off}}_s\big).
  \label{eq:abar}
\end{equation}
Two features matter for reading these. First, the two arms at a state are summarized by separate posteriors: with
two pairs per state, each arm has its own success rate there, and the pairing enters through the design, since both
arms start from the same state, rather than through the joint outcome of a pair. Second, $\Ploc$
weights states equally while $\bar a$ weights tasks equally, so that a task with several activation states cannot
carry the decision alone; a task contributes at most one state per discovery seed, two to four here, so the two weightings
differ little, and a candidate has to satisfy both.

\paragraph{Admission test.} In \cref{eq:gate}, $(\pi_{00},\pi_{01},\pi_{10},\pi_{11})\sim\mathrm{Dirichlet}(1+\text{counts})$
are the probabilities of the four paired outcomes, so the expected paired difference is $\pi_{10}-\pi_{01}$, and
\begin{equation*}
  \Padm=\Pr\big[\mathrm{Bin}(n_{10}+n_{01}+1,\tfrac12)\le n_{10}\big].
\end{equation*}
The gate uses the joint outcome of each pair, unlike \cref{eq:local}, because it runs one
pair per state: each arm then has a single outcome per state, its per-state posterior
$\mathrm{Beta}(1+y,\,2-y)$ is dominated by the prior, and a rescue counts as an effect of only $1/3$. Each task contributes one state, so $\bar a$ is the mean paired difference
$\bar D$. The rule is evaluated after every batch of five states, as in a group-sequential design.
The test runs against a plan of 20 states and stops early when more evidence cannot change the decision: after each
batch, the remaining states of the plan are simulated 2{,}000 times from a Dirichlet posterior over the four outcome
classes observed so far, and $P_1$ is the share of completions whose decision equals the current one. If
$P_1\ge0.99$ the candidate stops, admitted or rejected. At the plan, a candidate whose statistic is not on the
boundary ($\Padm\notin[0.5,0.9)$ and at least four states) is decided by the rule; a candidate on the boundary continues
in batches while $\bar a\ge0.10$, drawing from reserve held-out tasks when its queue is empty (on WebShop and
ScienceWorld), up to 120 states.
Since $\Padm$ depends only on the numbers of rescues and regressions, not on how rare they are, the threshold on $\bar a$
keeps a candidate with one rescue and nothing else from running to the cap.

\section{Experimental Setup}\label{app:setup}

\subsection{Benchmarks, Models and Budget}
\begin{table}[h]
\caption{Benchmark settings. Sets are discovery / validation / test; the test set is evaluated twice per harness.}
\label{tab:setup}
\centering\small
\setlength{\tabcolsep}{4pt}
\begin{tabular}{@{}lllll@{}}
\toprule
 & WebShop & ScienceWorld & AppWorld & GAIA2 \\
\midrule
Sets & 120 / 120 / 400 & 120 / 89 / 224 & 90 / 57 / 168 & 75 / 65 / 160 \\
Metric & success & score (0--100) & success & success (judge) \\
Step limit & 15 & 10--120 by task & 30 cells, 90 calls & 80 \\
Budget (rollouts) & 2{,}000 & 2{,}000 & 2{,}000 & 1{,}400 \\
Best-of-N, $N$ & 15 & 15 & 20 & 17 \\
\bottomrule
\end{tabular}
\end{table}

\paragraph{Data.} WebShop: goals of the 1{,}000-product build, drawn in a fixed hash order. ScienceWorld: all 30
task types, with discovery, validation and test tasks taken from the official train, dev and test variations.
AppWorld: the official train, dev and test-normal tasks. GAIA2: the 160-scenario \texttt{mini} set is the test
set; discovery and validation scenarios are drawn from the remaining public scenarios. On WebShop and ScienceWorld
\method{} may also draw on reserve tasks from the validation pool when a candidate has too few states at which it
activates; these rollouts are charged to the budget.

\paragraph{Models.} Qwen3.8-27B is served locally with vLLM (32k context; 65k on GAIA2); DeepSeek V4.1-Flash is
called through its API. The executor runs at temperature 0.4 with thinking disabled, in search and at test time.
Proposer and optimizer calls of every method use the same model at temperature 0.7. The executor's output limit
is 256 tokens on WebShop and ScienceWorld; on AppWorld 1{,}024 with Qwen3.8-27B and 4{,}096 with V4.1-Flash; on
GAIA2 4{,}096 with Qwen3.8-27B (1{,}024 for Best-of-N) and 1{,}024 with V4.1-Flash. GAIA2 success is decided by
the benchmark's judge with its default model, Llama-3.3-70B-Instruct.

\paragraph{Budget and evaluation.} The budget counts executor rollouts: for the baselines every rollout or
candidate evaluation; for \method{} discovery, candidate tests and confirmation, with a continuation from a
replayed state counted as one rollout. Step limits, output length, sampling and
scoring belong to a frozen runner that no harness can change, and every candidate harness of every method passes
the same legality check (it compiles, leaves the runner untouched and completes a two-task smoke run). The
returned harness is evaluated twice on the test set, with $H_0$ evaluated on the same tasks.

\paragraph{Repeated runs of the start harness.}\label{app:repeated} For \cref{fig:motivation}. Re-running the unchanged start harness, over all
ordered pairs of distinct runs of the same task: a failing task passes the second time in 23.5\% of pairs on
ScienceWorld (224 tasks $\times$ 5 runs) and 28.8\% on AppWorld (168 $\times$ 3); a passing task fails the second
time in 17.8\% and 21.5\%. Failed trajectories on tasks that $H_0$ passes in another run: 47.1\% on ScienceWorld (482 failed
trajectories) and 44.2\% on AppWorld (215). Passing and failing runs part at a single state in 21 of the 50 usable
unstable WebShop tasks (42\%), against 2.9\% when outcomes are shuffled among a task's runs (1,000 permutations).

\subsection{Baselines and References}\label{app:protocol}
\paragraph{Shared protocol.} One $H_0$ per benchmark, the executor model as proposer or optimizer, the same sets and
budget for every method, one legality check, and one returned harness per method, chosen without the test set.

\paragraph{GEPA.} The official \texttt{gepa} package~\citep{agrawal2025gepa} (release 0.1.4), loaded unmodified and
called through a custom adapter. The optimized component is the text of $H_0$'s instruction prompt; a candidate is
$H_0$ with only that text replaced, so the agent loop, parser and history handling are $H_0$'s. Reflection
minibatches (official default size 3) are drawn from the discovery tasks, and the validation tasks are
the Pareto and validation set. The reflection model is the executor model at temperature 0.7. Each rollout is one
metric call charged to the budget, and a run stops when a complete iteration no longer fits in what remains. The
returned harness is the candidate with the best validation score. Merging is off (the official default).

\paragraph{Meta-Harness.} Official loop~\citep{lee2026metaharness}: an agentic proposer with file-system access
reads all previous candidates' source, scores and trajectories and writes a complete new harness file; candidates are
scored on the search set; the winner is the highest search-set score. Adaptation: the editable object is the
benchmark's harness source (agent loop and prompt on WebShop; rule runtime and instructions on ScienceWorld;
\texttt{harness.py} and \texttt{instructions.txt} on AppWorld; the whole agent file, with its prompt texts, reply
parser, history handling and runtime rules, on GAIA2), not restricted to our edit space; the proposer is
the executor model (Qwen3.8-27B or V4.1-Flash) through an OpenAI-compatible agent running the official loop; the search set is our discovery
set at one seed; within the budget, 15 / 12--15 / 20 / 17 candidates are evaluated on WebShop / ScienceWorld / AppWorld / GAIA2, plus $H_0$; rounds and candidates
per round follow the official defaults until the budget is spent.

\paragraph{SkillOpt.} \citet{yang2026skillopt}: agent and harness frozen; the only editable object is a
natural-language skill document (300--2{,}000 tokens) injected into context; the optimizer reflects on 8 scored
rollouts per step and proposes add/delete/edit operations with a decaying ``textual learning rate'' (4 edits
$\to$ 2); an edit is accepted only on strict improvement on a selection set; 4 epochs with a slow update at the
end of each. Adaptation: the document is appended to the system prompt (WebShop), the instructions (ScienceWorld),
\texttt{instructions.txt} (AppWorld) or the general instructions of the agent (GAIA2); the optimizer is the executor model; rollouts on the discovery set, with a
hashed half as the selection set the method requires; epochs until the budget is spent. The final harness is
$H_0$ plus the best document. It is the prompt-only control: whether a paragraph of text can do what our rules do.

\paragraph{Best-of-N.} $N$ independent single-edit proposals from $H_0$ (\cref{tab:setup}), written
by \method{}'s proposer from the same prefix trees and cases (20 cases, two candidates per case); no candidate sees the
result of another. A proposal is valid if it compiles and its detector runs on the logs of $H_0$. Each valid proposal
is evaluated once, as $H_0$ plus that edit, on the discovery tasks at one seed, and the one with the highest
success is returned (ties: the earliest). There is no screen, no paired test and no gate: Best-of-N isolates what
\method{}'s selection adds to the same proposer.

\paragraph{References.} $H_0$ is our own observe--act loop with a short task instruction. The hand-written reference
is the published agent for each benchmark: the ReAct prompt on WebShop~\citep{yao2023react}, the ReAct baseline
released with SwiftSage~\citep{lin2023swiftsage} on ScienceWorld, and the default agents shipped with AppWorld (a 1.6k-word prompt with 26
environment-specific rules and a worked demonstration) and GAIA2. Each runs as published under the frozen runner of \cref{tab:setup} (executor, temperature 0.4, 256 output tokens on
WebShop and ScienceWorld, step limits), with the changes needed to connect it: on WebShop every \texttt{think} step of
the ReAct prompt uses one of the 15 model calls and the history keeps the last six messages; on ScienceWorld the
demonstration is chosen from the task description, since the harness cannot see the task type, and the oldest steps
are trimmed to fit the context. Under these constraints the references score below $H_0$ on ScienceWorld, on
WebShop with V4.1-Flash and on GAIA2 with Qwen3.8-27B; they stand for the published agents, not for tuned upper bounds.

\subsection{Search Cost in Tokens}\label{app:tokens}
Total tokens (prompt $+$ completion) spent in search, for the runs counted in
\cref{tab:cost}, the final-panel evaluation is not included.

\begin{table}[!ht]
\caption{Tokens spent in search, in millions (prompt $+$ completion), 27B / V4.1-Flash for each benchmark. Executor: all
rollouts of the search, a continuation from a replayed state counting only its own calls. Proposer: calls of the proposer or
optimizer of each method; thinking tokens count as completion. GAIA2 judge calls are
not included. Flash prompts are 60--97\% cache hits; 27B logs record no cache. $^{a}$Executor and optimizer together (one untagged
log); the optimizer share is given in parentheses below. $^{b}$Some optimizer or proposer calls were not logged (lower bound).
$^{c}$Local run with the same rollout count as in \cref{tab:cost}. $^{d}$Not logged; estimated from the turn count of every
rollout and the length of the skill document it ran with, using a per-turn token model fitted on $H_0$ rollouts of the same
benchmark and executor. The same estimate is off by $-15\%$ and $+18\%$ on two SkillOpt runs whose tokens were logged.}
\label{tab:tokens}
\centering\footnotesize
\setlength{\tabcolsep}{3pt}
\begin{adjustbox}{max width=\textwidth}
\begin{tabular}{@{}l rr rr rr rr@{}}
\toprule
 & \multicolumn{2}{c}{WebShop} & \multicolumn{2}{c}{ScienceWorld} & \multicolumn{2}{c}{AppWorld} & \multicolumn{2}{c}{GAIA2} \\
\cmidrule(lr){2-3}\cmidrule(lr){4-5}\cmidrule(lr){6-7}\cmidrule(lr){8-9}
 & 27B & Flash & 27B & Flash & 27B & Flash & 27B & Flash \\
\midrule
\multicolumn{9}{@{}l}{\emph{Executor}} \\
GEPA & 46.6 & 44.2 & 226.7 & 177.3 & 259.5 & 363.1 & 713.0 & 1{,}145.0 \\
SkillOpt & 59.5$^{d}$ & 44.5$^{a}$ & 233.1$^{d}$ & 256.4$^{a}$ & 221.4$^{d}$ & 319.7 & 785.3 & 1{,}317.4 \\
Meta-Harness & 64.7 & 32.1 & 139.3 & 201.4 & 189.7 & 336.7 & 770.7 & 916.2 \\
Best-of-N & 33.8 & 35.0 & 109.0 & 137.5 & 193.2 & 270.1 & 848.8 & 856.7 \\
\method{} & 23.9 & 21.5$^{c}$ & 71.7 & 93.8$^{c}$ & 170.0$^{c}$ & 150.6 & 342.6$^{c}$ & 913.9$^{c}$ \\
\midrule
\multicolumn{9}{@{}l}{\emph{Proposer / optimizer}} \\
GEPA & 0.7 & 0.7 & 0.4 & 0.4 & 1.7 & 1.1 & 0.8 & 0.8 \\
SkillOpt & 1.2$^{b}$ & (0.9)$^{b}$ & 1.4$^{b}$ & (1.4) & 1.7 & 1.8 & 1.7$^{b}$ & 1.8$^{b}$ \\
Meta-Harness & 10.9$^{b}$ & 6.9 & 9.5 & 7.6 & 15.0$^{b}$ & 10.3 & 16.6 & 10.3 \\
Best-of-N & 4.9 & 5.6 & 8.1 & 6.1 & 12.2 & 9.1 & 9.9 & 8.3 \\
\method{} & 0.9 & 0.6$^{c}$ & 4.5 & 2.6$^{c}$ & 8.8$^{c}$ & 3.2 & 0.4$^{c}$ & 3.8$^{c}$ \\
\bottomrule
\end{tabular}
\end{adjustbox}
\end{table}

\FloatBarrier  %
\section{Qualitative Examples}\label{app:qual}

\subsection{Selection of Admitted Edits}\label{app:edits}

\paragraph{WebShop (Qwen3.8-27B).}
\begin{description}\setlength{\itemsep}{2pt}
  \item \texttt{rewrite\_paging\_to\_open\_product} (rewrite). \emph{Instead of paging, the harness opened a listed product so you can verify its options and price. If it does not match the required options or price, return to the results and try another candidate or a narrower search.}
  \item \texttt{next\_before\_any\_product} (block\_once). \emph{You are about to go to the next results page without opening any product. Titles on results pages are incomplete; click a product code that plausibly matches the instruction to check its attributes/options, or re-search with different key words.}
  \item \texttt{multi\_search\_no\_buy} (note\_every). \emph{You have searched multiple times without buying anything. You must click a product code, select the required options, and click buy now to earn a reward. Stop re-searching; commit to the best product on the current results page and verify its options match the instruction.}
  \item \texttt{paged\_without\_examining\_product} (note). \emph{You moved to the next results page without opening any product. The item you need may be on the page you just left or the one you are on. Click `\textless{} prev' to go back (or stay), then click a product code to open its detail page and check attributes, options, and price BEFORE paging again. Blindly paging skips the right product and burns steps you cannot recover.}
  \item \texttt{futile\_research\_then\_page} (note\_every). \emph{Your two searches returned the same first product, so the result list has not changed. The product you need is likely already on this page. Click a product code listed here to open it and verify its options and price, instead of paging to the next results page.}
\end{description}

\paragraph{ScienceWorld (Qwen3.8-27B).} 
{\footnotesize
\begin{itemize}\setlength{\itemsep}{1pt}
  \item \texttt{env\_command\_conventions}. \emph{(1) If a command is ambiguous or rejected, do not repeat the same wording or send a bare list number. (2) Use the exact full object phrase shown, including any title, container, or location that distinguishes it. (3) After two failed attempts, run look around or objects to refresh names before trying a new verb.}
  \item \texttt{reference\_objects\_by\_own\_name}. \emph{Refer to objects by their own name, not by the container holding them: to act on a substance, use the substance's name (e.g. the 'focus on \textless{}substance\textgreater{}' command), not the cup/jug/bowl that contains it. If a command is rejected, do not retry similar wording: re-read the room listing and rephrase using the exact object name shown there.}
  \item \texttt{verb\_is\_scored\_action}. \emph{(1) Match each instruction subgoal to its exact command: 'focus on X' means run focus on X; 'move X to Y' means move X to Y; seeing, examining, or picking up X does not satisfy focus/move. (2) Do not loop through rooms with only teleport/look; once a candidate target is available, perform the required command in the required order before searching further.}
  \item \texttt{state\_change\_and\_completion\_policy}. \emph{(1) When a task names a state change, the verb fixes the required final state (melt=liquid, freeze=solid, boil/evaporate=gas); if the substance is not in the implied starting state, first convert it to that starting state. (2) If the environment lists numbered options, reply with the intended number; 'I'm not sure how to use X' means that device/object combination is invalid, so try another device. (3) After a process, verify the exact final state in the observation; if the episode has not ended, do not spam wait.}
  \item \texttt{use\_actual\_reading\_for\_threshold}. \emph{When a task asks for a melting point or branches on it: after focusing the thermometer and the solid, do not treat the solid's first temperature as the melting point. Heat it (activate heat source, move it there, wait) until it becomes liquid; the object may be renamed. If measuring the solid fails, look and run 'use thermometer on \textless{}liquid name\textgreater{}'. Use that temperature to compare the threshold and focus the required object.}
\end{itemize}}

\paragraph{AppWorld (V4.1-Flash).} 
{\footnotesize
\begin{itemize}\setlength{\itemsep}{1pt}
  \item \texttt{recompute\_venmo\_targets\_and\_action\_completion} (rewrite). \emph{Blocked a Venmo comment/like write that used preselected transaction IDs. The harness recomputed the target payments from the full coworker contact list and the received-transaction window, matching sender email exactly before writing. For action-only tasks it also completes without an answer.}
  \item \texttt{spotify\_recommendation\_api\_note} (note). \emph{Spotify has a dedicated API named show\_recommendations. If you have not already, print the full Spotify API list (slice it if output is truncated), inspect show\_recommendations, then page through its results and aggregate artists; do not substitute likes, reviews, or follows for recommendation data.}
  \item \texttt{spotify\_search\_songs\_pagination\_note} (note). \emph{Spotify search\_songs is paginated: a call with artist\_id but no page\_index/page\_limit may return only the first page, not every song by that artist. Before computing a minimum, maximum, count, or ranking over an artist's songs, fetch all pages by iterating page\_index from 0 with page\_limit up to 20 until a page returns fewer rows than page\_limit. Aggregate over the full list, and do not complete\_task from a single default response.}
  \item \texttt{complete\_task\_near\_step\_limit} (note\_every). \emph{You are near the step limit and have not called apis.supervisor.complete\_task. Stop exploring, use the best answer you already have, and call apis.supervisor.complete\_task(answer=...) now. An incomplete task cannot pass.}
\end{itemize}}

\end{document}